\documentclass[10pt,twocolumn,letterpaper]{article}

\usepackage[pagenumbers]{cvpr} 

\usepackage{cuted}     
\usepackage{caption}
\usepackage{subcaption}
\usepackage{multirow}
\usepackage{makecell}
\usepackage{stfloats}  

\usepackage{placeins}  
\usepackage{listings}  
\lstnewenvironment{prompt}{\lstset{basicstyle=\footnotesize\ttfamily, columns=fullflexible, keepspaces=true,
  breaklines=true, breakindent=0pt, frame=single, framerule=0.3pt, xleftmargin=0pt, xrightmargin=0pt,
  aboveskip=4pt, belowskip=8pt, showstringspaces=false, escapeinside={(*}{*)}, literate={×}{{$\times$}}1}}{}

\definecolor{cvprblue}{rgb}{0.21,0.49,0.74}
\usepackage[pagebackref,breaklinks,colorlinks,allcolors=cvprblue]{hyperref}
\usepackage[capitalize]{cleveref}

\def\confName{CVPR}
\def\confYear{2027}

\newcommand{\bench}{ConstructionBench\xspace}
\newcommand{\gpt}{GPT~6.1~Sol\xspace}
\newcommand{\claude}{Claude~Opus~5.5\xspace}
\newcommand{\argon}{Gemini~4~Argon\xspace}
\newcommand{\kimi}{Kimi~K3\xspace}
\renewcommand{\paragraph}[1]{\vspace{1.25mm}\noindent\textbf{#1}\hspace{0.4em}}

\title{ConstructionBench: How Does Collaborative Visual Construction Scale?}

\author{Jasin Cekinmez$^*$ \quad Addison J. Wu$^*$ \quad Thomas L. Griffiths \quad Zhuang Liu \quad Karthik Narasimhan\\
Princeton University}

\makeatletter
\def\abstract{\iftoggle{cvprpagenumbers}{}{\thispagestyle{empty}}%
   \centerline{\large\bf Abstract}\vspace*{8pt}\noindent\it\ignorespaces}

\makeatother

\begin{document}

\twocolumn[{%
\renewcommand\twocolumn[1][]{#1}%
\maketitle
\vspace{-1.5em}
\begin{center}
\includegraphics[width=\textwidth]{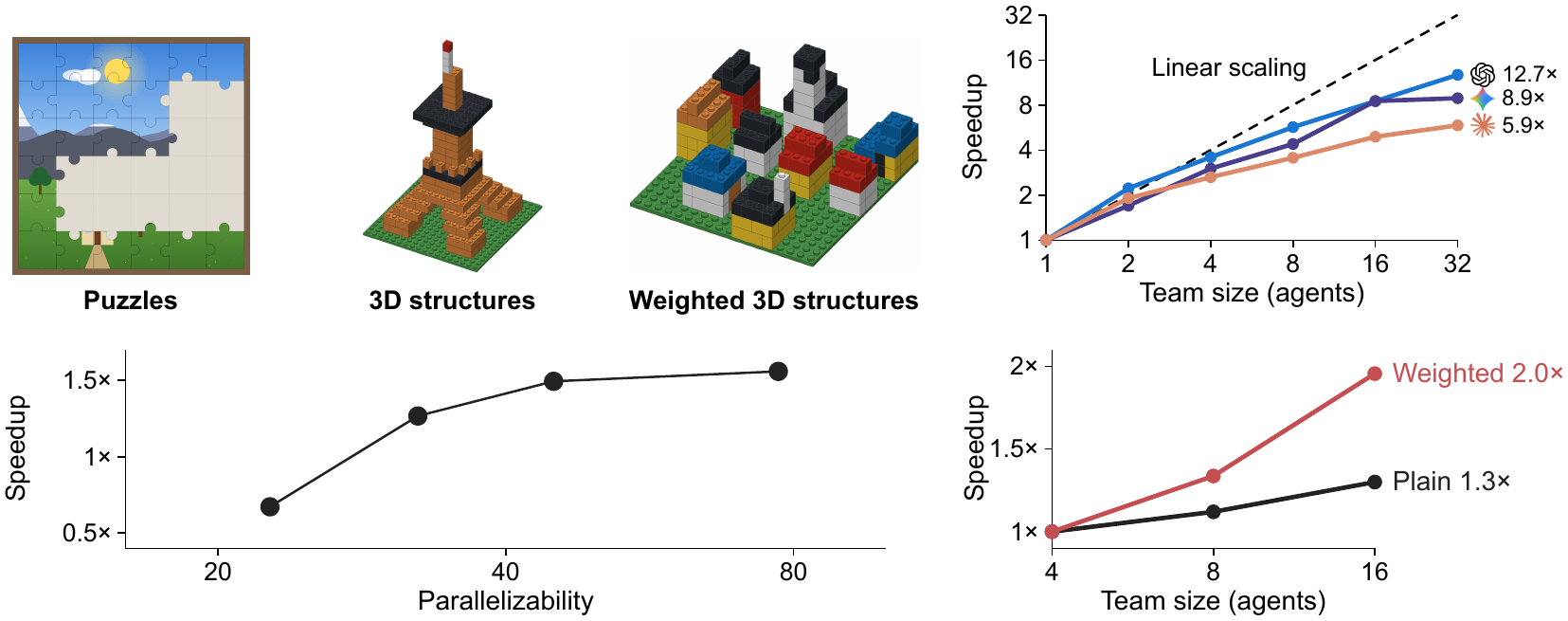}
\captionof{figure}{\textbf{ConstructionBench.} Agents collaborate to assemble jigsaw puzzles and 3D structures, including tasks requiring coordinated lifting (top left). Larger teams complete tasks faster, but gains diminish as team size increases (top right). For 3D structures, designs with greater parallelizability, measured by layer perimeter, benefit more from additional agents, while narrow 3D structures can experience slowdowns (bottom left). Across identical 3D structures, requiring joint lifts increases the benefits of larger teams (bottom right).}
\label{fig:teaser}
\end{center}
\vspace{0.6em}
}]

\begin{abstract}
Collaborating in the physical world requires agents to plan their work, keep track of progress, and coordinate their actions. How well do these abilities scale as AI agent teams grow? We introduce \bench, a benchmark where teams of AI agents work together to assemble jigsaw puzzles and 3D brick structures in a shared environment, where their actions can help or interfere with one another. Across frontier models, we find that larger teams generally build faster, but with diminishing returns. Doubling a jigsaw team from one to two agents yields a median 1.7$\times$ speedup, compared with 1.2$\times$ from 16 to 32 agents. Larger tasks benefit more from additional agents, but oversized teams can perform worse. Tasks requiring agents to move objects together take longer, but benefit more from additional agents than tasks without such constraints. \bench provides a foundation for studying how AI agents coordinate and build together in shared physical environments.\end{abstract}

\section{Introduction}
\label{sec:intro}
{\renewcommand\thefootnote{}\footnotetext{$^*$Equal contribution.\\Code: \href{https://github.com/addisonwu05/ConstructionCollabBench}{github.com/addisonwu05/ConstructionCollabBench}}}%

\begin{figure*}[t]
\centering
\includegraphics[width=\textwidth]{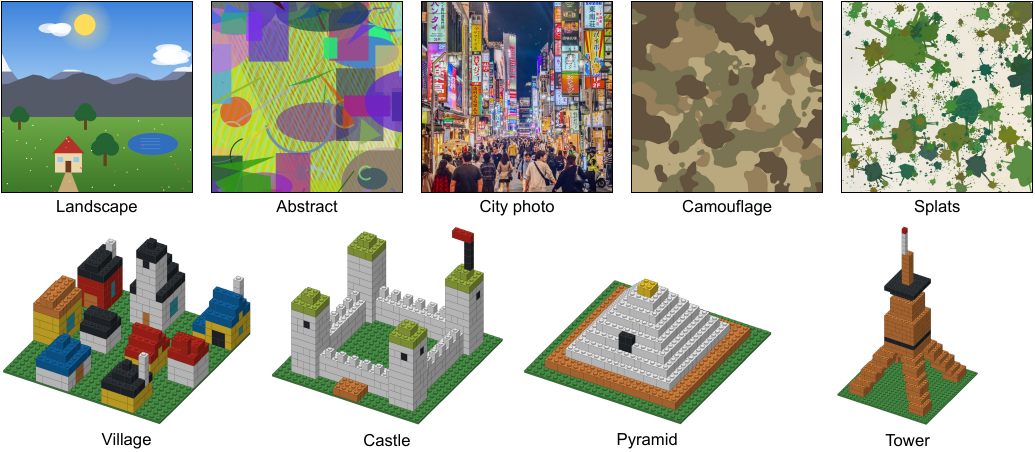}
\caption{\textbf{Images and designs in \bench.} Jigsaw images run from easiest to hardest by spatial color autocorrelation, how much a piece's color tells where it belongs (top). Brick designs run from most to least parallelizable, measured by the perimeter of each layer (bottom).}
\label{fig:gallery}
\vspace{0.4em}
\centering
\small
\begin{tabular*}{\textwidth}{@{\extracolsep{\fill}}llll@{}}
\toprule
Task & Sizes & Team sizes (agents) & Heavy bricks \\
\midrule
Puzzles & 9, 36, 144, 324 pieces & 1, 2, 4, 8, 12, 16, 32 & -- \\
3D structures & 36, 144, 324 bricks & 4, 8, 16 & 0\%, 25\%, or 50\% of bricks \\
\bottomrule
\end{tabular*}
\captionof{table}{\textbf{Task sizes and team sizes.} Puzzle sizes count pieces and 3D structure sizes count bricks.}
\label{tab:sizes}
\end{figure*}

As AI agents are increasingly developed to perceive and act in the physical world \citep{zitkovich2023rt2,gemini2025robotics,black2025pi05}, an important question is how effectively multiple agents can collaborate in visual environments. Working in teams offers a way to divide the workload, but also introduces new challenges. Agents must decide who does what, adapt to one another's actions, and avoid interfering with work already underway. Whether adding more agents improves performance depends not only on their individual capabilities, but also on how effectively they work together.

Visual construction provides a setting for examining these challenges. Agents work toward a common goal while continuously changing the environment their teammates observe. Some parts of a build can proceed independently, while others require coordinated action. Moreover, completing the work requires agents to recognize and repair mistakes, not simply place more pieces. These properties make construction a useful test of how collaboration changes as AI teams grow.

Research on multi-agent systems has shown that agent count and coordination structure affect performance in reasoning and tool-use tasks \citep{li2024more,qian2025scaling,kim2025towards,mieczkowski2026language,mieczkowski2026improving}. Embodied work studies cooperation in household environments \citep{puig2021watchandhelp,zhang2024building}, while TeamCraft evaluates multimodal collaboration and generalization to different team sizes in Minecraft \citep{long2024teamcraft}. We study how team size affects the speed and correctness of concurrent visual construction. By varying task size independently of team size, and introducing constraints that require joint action, we examine when additional agents accelerate shared work and where their benefits diminish.

Visual construction provides a concrete setting for this study. Agents work toward a common reference image, making both their progress and their errors measurable as they act. Some physical actions, such as lifting heavy objects, require several agents. We introduce \bench, a benchmark where teams assemble jigsaw puzzles and 3D structures (\cref{fig:teaser}). Agents observe the shared workspace, communicate with teammates, and act concurrently. In weighted 3D structures, some bricks require multiple agents to lift together. We evaluate frontier models over 982 runs, varying team size, task size, and lifting requirements.

Larger teams generally build faster, especially on larger tasks, but the gains diminish as teams grow (\cref{fig:teaser}). On the largest jigsaws, adding agents eventually lowers final correctness as teammates increasingly interfere with one another. Physical constraints change the value of additional agents: when bricks require joint lifts, larger teams achieve greater speedups than on the same builds without weights, with some agents building while others help with lifts. Faster construction, however, does not ensure a correct result. On 3D structures, teams often place every brick and agree that the model is complete despite differences from the reference images, leaving little benefit from additional builders once progress stalls.

\section{\bench}
\label{sec:bench}

\bench evaluates teams on a shared visual construction task: reproduce a reference image using pieces or bricks in a shared workspace. Teammates use the same model with separate contexts and coordinate through messages and a shared whiteboard. We measure progress by correctly placed pieces in puzzles and correctly colored studs in 3D structures. \cref{tab:sizes} lists the task sizes and team sizes we evaluate.

\paragraph{Jigsaw puzzles.} Agents reconstruct a reference image from shuffled, randomly rotated pieces. Puzzles range from 9 to 324 pieces and use five images that vary in how easily their pieces can be distinguished (\cref{fig:gallery}). 

\paragraph{3D brick structures.} Agents build the 3D structures using 36 to 324 bricks, guided by front, back, and top reference views (\cref{fig:gallery}). They can place bricks directly on the shared 3D structure or assemble sections separately and attach them. Incorrect placements are permitted, requiring agents to identify and correct mistakes by comparing their work with the reference views.

\begin{figure*}[t]
\centering
\includegraphics[width=\textwidth]{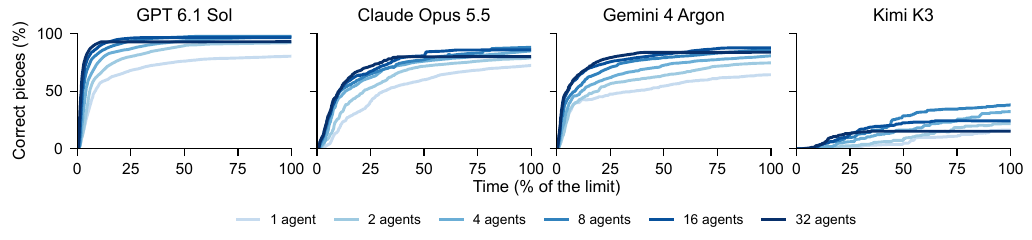}
\caption{\textbf{Progress on jigsaws.} Average correctness over time for each model and team size, across all puzzle sizes (9 to 324 pieces). Time is normalized by each puzzle size's limit. Larger teams generally progress faster, but 32-agent teams achieve lower final correctness than teams of 8 or 16 agents across all models.}
\label{fig:progress}
\vspace{0.5em}
\includegraphics[width=\textwidth]{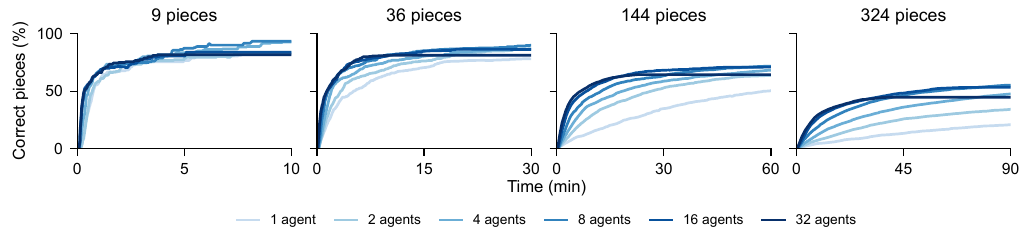}
\caption{\textbf{Jigsaw progress by puzzle size.} Average correctness over time for each team size, averaged over all four models. Larger teams help little on small puzzles and most on large ones. On the 324-piece puzzle, 32-agent teams progress fastest early on but end lower than teams of 8 or 16.}
\label{fig:jigsize}
\end{figure*}

\paragraph{Weighted bricks.} Heavy bricks introduce actions that agents cannot complete alone. In this variant, about 25\% or 50\% of bricks require two or three agents to lift. Agents discover these requirements by attempting lifts and recruit teammates.

\paragraph{Observations and actions.} Agents interact with the environment through tool calls. Inspecting the table, build, or box returns an image and a text list of pieces or bricks and their positions. The box also contains the reference image. Agents can pick up, rotate, place, move, remove, and hand objects to teammates. In 3D tasks, they can also assemble sections separately before attaching them to the shared structure. Agents communicate through messages and a shared whiteboard. Because both reasoning and actions take time, agents work concurrently, and the environment may change between observation and action.

\begin{figure*}[t]
\centering
\includegraphics[width=\textwidth]{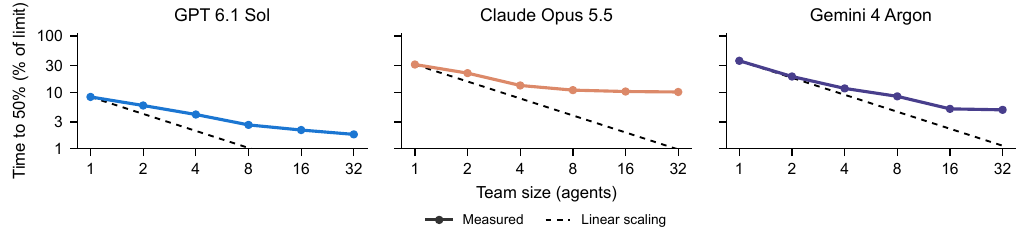}
\caption{\textbf{Jigsaw speedup.} Time to reach 50\% correctness, averaged across puzzle sizes and normalized by the time limit. Dashed lines show linear scaling from one agent. All three models fall further below linear scaling as teams grow. \kimi never reaches 50\% and is not shown.}
\label{fig:timesize}
\end{figure*}

\paragraph{Time and cost limits.} Runs end when the build is correct, the time limit is reached, or the model cost cap is exhausted. Time limits range from 10 minutes for 9-piece puzzles to 90 minutes for the largest puzzles and 3D structures. Cost caps range from \$5 to \$150 for puzzles and are fixed at \$50 for 3D structures. Both limits depend on task size, not team size, so larger teams share the same budget despite using more agents.

\paragraph{Runs and aggregation.} We evaluate each combination of model, task size, and team size once per image or design, including both weight conditions for 3D structures, for a total of 982 runs. All models and team sizes start each puzzle from the same shuffled layout to ensure fair comparisons. We average results across images or designs and models, and measure speedups by the time each team's mean progress curve takes to reach 50\% correctness.

\paragraph{Measuring difficulty.} We quantify how hard each picture and design is from the target alone. For jigsaw images, we use the spatial color autocorrelation of the pieces' mean colors (multivariate Moran's $I$~\citep{moran1950notes}). It is high when neighboring pieces share colors, so a piece's color indicates where it belongs, and low when similar colors are scattered across the image. For brick designs, we use the perimeter per layer: the length of each layer's outline in studs, averaged over its layers. A longer perimeter offers more places where agents can add bricks at the same time without crowding one another, so a design with more perimeter is more parallelizable.

\section{Results}
\label{sec:results}

\subsection{Overall Results}
\label{sec:overall}

\paragraph{Larger tasks are harder to finish.} As tasks grow, agents finish less often and take longer when they succeed. For jigsaws with 36, 144, and 324 pieces, solve rates fall from 100\% to 73\% and 36\%, while median completion times among successful runs rise from 2.8 to 15 and 45 minutes. We see the same pattern for 3D structures: solve rates fall from 72\% to 36\% and 22\%, with successful runs taking a median of 3.9, 9.0, and 11.6 minutes. 

\paragraph{3D structures are harder to finish than puzzles.} Teams complete fewer 3D structures than jigsaws (44\% versus 70\%), despite reaching similar final correctness (82\% versus 86\%). In unsuccessful 3D structure runs, agents typically place nearly all the bricks but leave some in the wrong positions. They then stop without recognizing or correcting these errors. \Cref{sec:why} examines why agents struggle to identify these mistakes.

\paragraph{\gpt performs best overall.} \gpt achieves the highest final correctness across all tasks and sizes, tying with \claude and \argon on the 36-piece jigsaw. It also completes the most weighted builds, finishing 42 of 72, compared with 33 for \argon and 22 for \claude. \kimi performs substantially worse, solving 12 of 140 puzzles (none above 36 pieces), only 3 weighted builds, and no 36-brick 3D structures.

\paragraph{Amdahl's law describes jigsaw speedups.} Recent work proposes treating LLM teams as distributed systems and finds that many of the advantages and challenges of distributed computing also arise in LLM teams~\citep{mieczkowski2026language}. Following this view, we fit Amdahl's law~\citep{amdahl1967validity}, $T(n)=a\left((1-p)+p/n\right)$, to the time $T(n)$ that teams of $n$ agents need to reach 50\% correctness. The fit is within about 7\% at every puzzle size. The serial share $1-p$, the part of the work that more agents cannot speed up, falls from 21\% on the 36-piece puzzle to 7\% and 9\% on the 144- and 324-piece puzzles, which limits the possible speedup to about 5$\times$ on 36 pieces and 11--14$\times$ on the larger puzzles. On the 324-piece puzzle, adding a coordination cost that grows with the number of agent pairs, as in the Universal Scalability Law~\citep{gunther2007guerrilla}, lowers the fit error to 2\% and predicts that teams stop getting faster at about 25 agents. On 3D structures, heavy bricks lower the serial share from 28--75\% to 8--21\%.

\begin{figure*}[t]
\centering
\includegraphics[width=\textwidth]{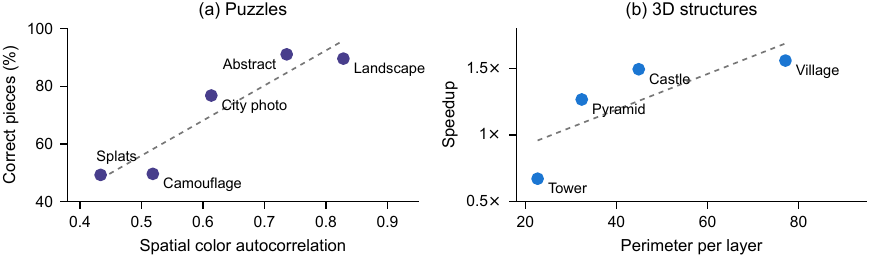}
\caption{\textbf{What makes a build hard.} (a) On larger puzzles (144 and 324 pieces), visually easier images are solved more accurately ($r = 0.94$). On smaller puzzles (9 and 36 pieces), they are solved faster ($r = -0.67$). (b) Structures that allow more agents to work at once benefit more from larger teams ($r = 0.79$). We measure this using perimeter per layer and compare speedups from 4 to 16 agents on structures without weights.}
\label{fig:difficulty}
\end{figure*}

\begin{figure*}[t]
\centering
\includegraphics[width=\textwidth]{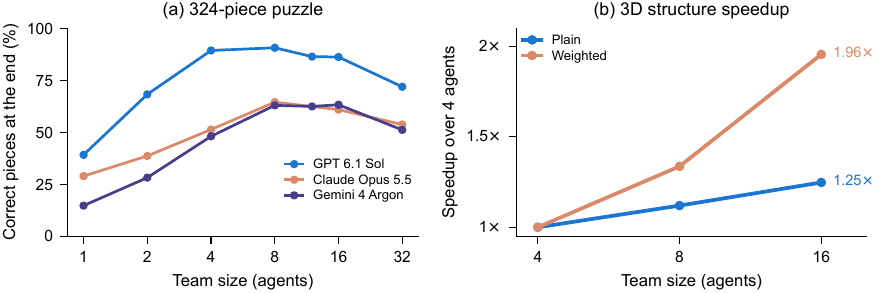}
\caption{\textbf{Team scaling on large puzzles and 3D structures.} (a) On the 324-piece jigsaw, teams of 8 to 16 agents achieve the highest final accuracy, while 32-agent teams perform worse because they reach their cost limits sooner, highlighting cost inefficiency of arbitrary large teams. (b) On 3D structures, adding agents is more effective in speeding up builds with heavy bricks more than those without.}
\label{fig:scaling3d}
\vspace{0.5em}
\includegraphics[width=\textwidth]{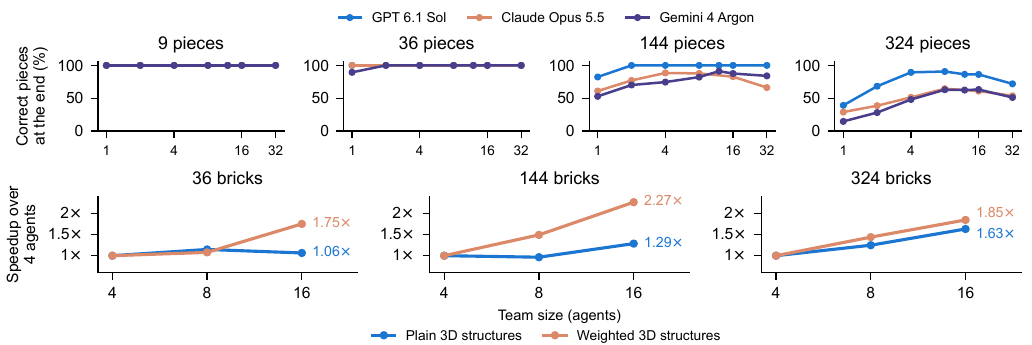}
\caption{\textbf{Team scaling by task size.} Top: final correctness on each puzzle size, which rises with team size only on larger puzzles. Bottom: speedup over 4 agents on each 3D structure size, averaged over designs; heavy bricks increase the speedup from 16 agents at every size. Results average \gpt, \claude, and \argon.}
\label{fig:scalesize}
\end{figure*}

\subsection{Scaling with Team Size}
\label{sec:scaling}

\paragraph{Diminishing returns to team size.} Larger jigsaw teams make progress more quickly, but each doubling yields a smaller speedup (\cref{fig:teaser,fig:timesize}). Measured by the time needed to place half the pieces correctly, the median speedup drops from 1.69$\times$ for one to two agents to 1.43$\times$ for four to eight and 1.22$\times$ for 16 to 32, compared with 2$\times$ under linear scaling. 

\paragraph{Larger puzzles benefit more from additional agents.} Adding agents speeds up teams on every puzzle size, but the gains diminish more quickly on smaller puzzles (\cref{fig:jigsize}). On the 36-piece jigsaw, doubling the team from 8 to 16 agents yields only a 1.08$\times$ speedup in reaching half the pieces correctly placed, compared with 1.49$\times$ on the 144-piece jigsaw. Overall, increasing from one to 32 agents yields speedups of 2.9–6.0$\times$ on the 36-piece puzzle, compared with 5.8–13.2$\times$ on the 144-piece puzzle. Larger puzzles also benefit in final accuracy. On the 324-piece jigsaw (\cref{fig:scaling3d}a), average correctness rises from 28\% with one agent to 73\% with eight, while the 36-piece puzzle is already nearly perfect with one agent. However, accuracy on larger puzzles peaks at 8 to 16 agents and declines at 32, even as teams continue to make faster initial progress. Because every team has the same cost cap per run, 32-agent teams spend it fastest and often stop well before the time limit. \Cref{sec:why} examines how interference between agents also contributes to this decline.

\paragraph{Larger teams offer limited gains on 3D structures.}Adding agents produces smaller and less consistent speedups on 3D structures (\cref{fig:scaling3d}b and \cref{fig:scalesize}). Increasing from 4 to 16 agents yields speedups of 1.3 to 1.6$\times$ on the pyramid, castle, and village, but slows construction on the tower (\cref{fig:difficulty}b). The tower is too narrow for many agents to work at once. Larger teams also show little improvement in final accuracy: across the four models, teams of 4, 8, and 16 agents finish with 74\%, 73\%, and 70\% of the structure built correctly, respectively. In unsuccessful runs without weights, teams typically complete about 80\% of the structure within the first third of the time limit, then make little further progress. Additional agents help teams build faster initially, but do not fix the remaining errors.

\subsection{The Cost of Heavy Bricks}
\label{sec:heavy}

\begin{figure*}[t]
\centering
\includegraphics[width=\textwidth]{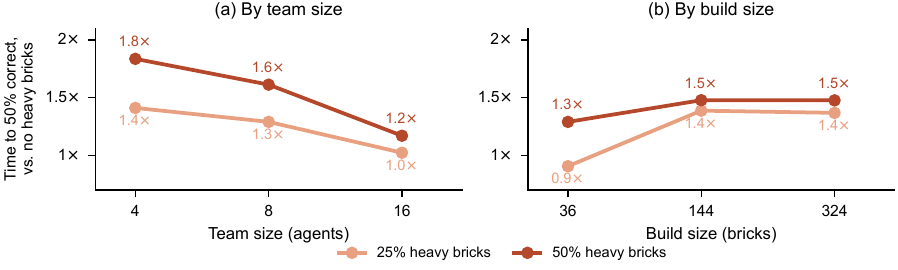}
\caption{\textbf{Quantifying how heavy bricks slow smaller teams more.} We compare the time to reach 50\% correctness with heavy bricks to the time for the same team and build without them. The delay decreases as teams grow (a) and increases with build size before leveling off (b). Teams take longer when half the bricks are heavy (dark) than when a quarter are heavy (light).}
\label{fig:weights}
\end{figure*}

\paragraph{Joint lifting slows construction but not final accuracy.} Teams required to lift heavy bricks together take 1.4$\times$ as long to place half the structure correctly (\cref{fig:weights}), but achieve similar final results. Teams complete 44\% of builds without weights and 45\% with weights, reaching 82\% correctness in both conditions. Weighted teams make slower initial progress but catch up by halfway through the time limit. Among unsuccessful runs, weighted teams reach their final accuracy after a median of 32\% of the time limit, compared with 20\% without weights. Thus, joint lifting slows construction but does not substantially change how much teams ultimately build correctly.

\paragraph{Heavy bricks slow larger builds more.} Requiring agents to lift heavy bricks together increases construction time by 1.1$\times$ on 36-brick structures, compared with 1.4$\times$ on 144- and 324-brick structures (\cref{fig:weights}b). However, doubling the share of heavy bricks from 25\% to 50\% increases construction time by only 1.19$\times$. Thus, larger builds face greater slowdowns from joint lifting, but doubling the number of bricks requiring help does not double the time needed.

\paragraph{Heavy bricks cause less delay in larger teams.} Weighted teams take 1.5$\times$ as long as plain teams to reach 50\% correctness with 4 agents, 1.4$\times$ with 8, and 1.1$\times$ with 16 (\cref{fig:weights}a). Growing from 4 to 16 agents yields a mean speedup of 1.96$\times$ with weights, compared with 1.25$\times$ without (\cref{fig:scaling3d}b). Larger teams thus gain more from additional agents when individual actions require collaboration. Their logs show a corresponding division of work, with some agents building while others stand by to help with lifts (\cref{sec:why}).

\subsection{Geometry and Visual Ambiguity}
\label{sec:hard}

\paragraph{The narrow tower limits parallel work.} The tower has the shortest perimeter per layer, at 23 studs, compared with 77 for the village (\cref{fig:teaser}). More perimeter provides more places for agents to add bricks at the same time. Larger teams build the tower more slowly, while the village gains the most from additional agents; across designs, perimeter per layer and the speedup from 4 to 16 agents correlate at $r = 0.79$ (\cref{fig:difficulty}b).

\paragraph{Visually difficult puzzles are harder to solve.} Camouflage and splats have the lowest spatial color autocorrelation (0.52 and 0.43, compared with 0.61–0.83 for other images), making it harder to determine where pieces belong (\cref{fig:difficulty}a). On larger puzzles (144 and 324 pieces), teams solve only 7 of 40 camouflage puzzles and 6 of 40 splats puzzles, compared with 30 of 40 landscape puzzles. Across images, higher autocorrelation is strongly associated with greater final accuracy ($r = 0.94$). On smaller puzzles, which teams nearly always solve, the difference appears in speed: camouflage takes roughly twice as long as other images, with higher autocorrelation associated with shorter solve times ($r = -0.67$).

\begin{figure*}[t]
\centering
\includegraphics[width=\textwidth]{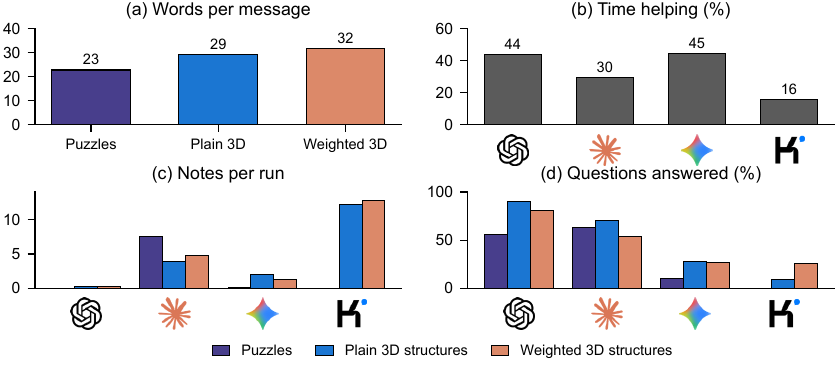}
\caption{\textbf{Communication and helping behavior.} (a) Mean words per message in each task. (b) Share of time agents spend standing by to help a teammate lift in weighted 3D structures. (c) Whiteboard notes agents write per run. (d) Share of questions that get an answer.}
\label{fig:behavior}
\end{figure*}

\section{Why Teams Succeed and Fail}
\label{sec:why}

We now turn to how agents collaborate, combining behavioral measures with qualitative observations from their conversations and actions. This gives a closer view of the strategies teams develop and the difficulties they encounter.

\paragraph{Coordination is harder on 3D structures.} Agents send roughly 0.6–0.7 messages per minute on puzzles and unweighted 3D structures. However, their messages are longer on 3D tasks, averaging 23 words on puzzles, 29 on unweighted structures, and 32 on weighted structures (\cref{fig:behavior}a). Communication problems are also more common on 3D tasks. The judges identify agents ignoring or contradicting messages, duplicating work, or leaving requests unanswered in 46\%–52\% of 3D runs, compared with 11\% of puzzle runs.
 
\paragraph{Models coordinate in different ways.} \gpt agents begin communicating after about 5 seconds, compared with 20–25 seconds for \claude. \argon and \kimi are the least responsive, answering only 10\%–28\% of questions they receive (\cref{fig:behavior}d). Models also differ in how often they observe their surroundings. When placing pieces, \gpt agents rely on views taken 3–4 seconds earlier, while \argon agents use views about a minute old. Whiteboard use varies as well: \claude writes 4–7.5 notes per run and \kimi about 12, while \gpt writes almost none (\cref{fig:behavior}c). \kimi teams also spend about 11 minutes planning before placing their first brick, recording coordinates for each section.

\paragraph{Teams divide into builders and helpers.} With heavy bricks, the share of agents who never place a brick roughly doubles from 10\% to 21\%; nearly all of them (597 of 598) stand by to help a teammate lift. Agents spend 16\% (\kimi) to 45\% (\argon) of their time helping in this way (\cref{fig:behavior}b). Communication also becomes more directed: the share of messages addressed to a named teammate rises from 34\% to 48\%, and teams send 21\% more messages per minute. Meanwhile, collisions over bricks fall by more than half. This division of labor emerges without assigned roles.

\paragraph{Larger teams interfere more with one another.} On the largest jigsaw, adding agents reduces correctness and increases interference. As teams grow from 4 to 32 agents, each agent places fewer pieces per minute, dropping from 0.73 to 0.34. Failed attempts per placed piece rise from 9 to 14, while attempts to move pieces already taken by teammates increase from 0.4 to 1.3. Agents also remove correct pieces more often, nearly doubling from 2.7 to 4.9 per 100 placements. These results suggest that larger teams increasingly duplicate work and undo one another's progress. Correct pieces are also removed more often on unweighted 3D structures than on puzzles, at 2.8 versus 2.1 per 100 placements.

\begin{figure}[t]
\centering
\includegraphics[width=\columnwidth]{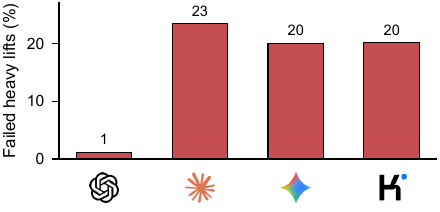}
\caption{\textbf{Agents retry heavy lifts alone.} Share of failed heavy lifts in weighted 3D structures where an agent tried alone again on a brick it had already failed to lift alone. \gpt agents almost never repeat their own failed lift.}
\label{fig:retries}
\end{figure}

\paragraph{Agents repeat heavy lifts without helpers.} Agents often repeat solo lifts after learning that a brick requires help. Such retries account for 23\% of failed heavy lifts for \claude, 20\% for \kimi, 20\% for \argon, and 1\% for \gpt (\cref{fig:retries}). These retries occur while the earlier failure remains in the agent's context and become less frequent as that context grows. \argon agents often ask for help but attempt the lift before a helper arrives. These failures show that recognizing a dependence on teammates does not always translate into coordinating the action successfully.

\section{Related Work}
\label{sec:related}

\paragraph{Agent evaluation and collaboration.} Agents \citep{yao2023react,yang2024sweagent} are evaluated on software, web, computer, and tool-use tasks \citep{jimenez2024swebench,zhou2024webarena,mialon2024gaia,liu2024agentbench,xie2024osworld,yao2025taubench}, and on work sustained over longer horizons \citep{backlund2025vendingbench,kwa2025measuring,chen2026ceobench}. Multi-agent systems extend these capabilities through collaborative workflows \citep{li2023camel,hong2024metagpt,chen2024agentverse,qian2024chatdev,wu2024autogen,mieczkowski2026improving} and debate \citep{du2024improving,liang2024encouraging}. Studies of agent scaling examine how performance depends on agent count and coordination structure \citep{li2024more,zhuge2024gptswarm,qian2025scaling,kim2025towards,mieczkowski2026language}, while other work analyzes failures \citep{cemri2025why}, adversarial influence \citep{wu2026adversarial}, and the ability to cooperate and reason about others \citep{li2023theory,piatti2024cooperate,kosinski2024evaluating,agashe2025llmcoordination,zhu2025multiagentbench}. Simulations of agent societies also study social behavior \citep{park2023generative,altera2024project}. Our focus is how team size affects the speed and correctness of shared visual construction, where agents' concurrent actions change the workspace for their teammates.

\paragraph{Embodied collaboration and visual construction.} Environments such as Overcooked-style games \citep{carroll2019utility,sun2025collabovercooked,mieczkowski2025predicting,gong2024mindagent}, Hanabi \citep{bard2020hanabi}, and Diplomacy \citep{meta2022humanlevel} test coordination, as do household \citep{puig2021watchandhelp,zhang2024building} and multi-robot tasks \citep{chen2024scalable}. Construction in Minecraft supports architect--builder dialogue \citep{narayanchen2019collaborative,kiseleva2022interactive} and collaboration among language model agents \citep{long2024teamcraft,white2025collaborating,fu2026craftutopia}. Related work develops agents for open-world tasks \citep{wang2024voyager}, methods and benchmarks for planning and generating brick structures \citep{wang2022translating,walsman2022break,pun2025generating,tang2025legopuzzles}, and jigsaw tasks for vision models \citep{cho2010probabilistic,noroozi2016unsupervised,lyu2025jigsawpuzzles} and human groups \citep{shen2018solving}. These construction tasks also draw on spatial reasoning, which remains challenging for vision-language models \citep{tong2024eyes,chen2024spatialvlm,fu2024blink,rahmanzadehgervi2024vision,yang2025thinking}. \bench studies how visual construction scales when team size, task size, and joint-action requirements can be varied within the same environment.

\paragraph{Scaling in human teams.} Research on human groups distinguishes the benefits of additional workers from losses due to coordination and reduced individual effort \citep{steiner1972group,ingham1974ringelmann,latane1979many,karau1993social,mao2016experimental}. Brooks \citep{brooks1975mythical} describes how adding workers can delay a project, while other studies examine how people underestimate coordination costs \citep{heath2000coordination,staats2012team}. Communication and common ground also affect collective performance \citep{clark1991grounding,woolley2010evidence}. Amdahl's law formalizes a related constraint: sequential work limits the speedup achievable through parallelism \citep{amdahl1967validity}. These ideas motivate our measurements of progress and interference as agent teams grow.

\section{Conclusion and Discussion}
\label{sec:conclusion}

\bench studies how AI agents collaborate on visual construction tasks as teams grow. We find that adding agents generally speeds up construction, but with diminishing returns, and larger teams can sometimes perform worse. The benefits depend on the nature of the work: larger tasks offer more opportunities for parallel progress, while constrained spaces limit how many agents can contribute at once. Tasks requiring joint action benefit more from additional agents, even though coordination itself takes time. These findings suggest that scaling multi-agent systems requires understanding not only how many agents are available, but how effectively they can work together.

In weighted builds, agents naturally take on different roles, with some placing bricks and others helping with lifts. An agent can therefore contribute without directly placing anything. This illustrates a broader challenge in evaluating multi-agent systems: individual productivity does not always reflect an agent's contribution to the team. As agents take on more complex tasks, effective collaboration may depend increasingly on their ability to recognize what teammates need, adapt their roles, and coordinate actions that no individual could complete alone.

Larger teams often make rapid initial progress on 3D structures but struggle to identify and repair remaining errors. Adding more agents does little to overcome this problem. This points to an important distinction between executing work and evaluating its correctness. Reliable collaboration requires agents not only to carry out tasks together, but also to monitor collective progress, recognize mistakes, and coordinate corrections. These abilities may become increasingly important as AI teams undertake longer and more complex tasks in which early errors can affect subsequent work.

\enlargethispage{\baselineskip}  
\bench abstracts physical construction into tool-based interactions, with grid-aligned bricks and simplified lifting constraints. We evaluate four frontier models at medium reasoning effort in homogeneous teams, with 3D teams of up to 16 agents. Future work could extend these experiments to larger and heterogeneous teams, more realistic physical environments, and tasks requiring sustained coordination over longer periods. More broadly, \bench provides a setting for studying how groups of AI agents can move beyond parallel execution toward reliable, coordinated action in shared physical environments.

\section*{Acknowledgements}
We are grateful for Laude Institute for providing API credits through the Laude Slingshots // FIVE batch, as well as through a Gemini Academic Program Award to TLG.

{
    \small
    \bibliographystyle{ieeenat_fullname}
    \bibliography{main}
}

\clearpage
\onecolumn
\appendix
\begin{center}\Large\textbf{Supplementary Material}\end{center}
\vspace{1em}
\suppressfloats[t]  
\renewcommand{\thesection}{\Alph{section}}

\section{Benchmark Details}
\label{app:bench}

\begin{table}[htb]
\centering
\small
\setlength{\tabcolsep}{3.4pt}
\begin{tabular}{@{}lll@{}}
\toprule
 & Puzzles & 3D structures \\
\midrule
Look & table, puzzle, box, inspect & table, model, box \\
Handle & take, put, give, turn, try fit & take, put, give \\
Build & place, move, remove, detach & place, remove, attach, lift \\
Talk & \multicolumn{2}{l}{say, point, show, write, edit, and read whiteboard notes} \\
Other & wait & wait, help (weighted only) \\
\bottomrule
\end{tabular}
\caption{\textbf{Tools available to each agent.} Weighted 3D structures add \texttt{help} for joint lifts.}
\label{tab:tools}
\end{table}

\paragraph{Actions.} Agents observe and manipulate the workspace, communicate, and maintain a shared whiteboard through tool calls (\cref{tab:tools}). Observations include images and text, and both reasoning and actions take time. Agents act concurrently, so they can compete for the same piece or act on a view that a teammate has since changed.

\paragraph{Observations and tools.} Agents interact through the tools listed in \cref{tab:tools}. A workspace observation shows loose jigsaw pieces or one example of each brick type, with identifiers and counts. Observations of the build include an image from a selected view and a text list of piece or brick positions; observations of the box provide the reference image. Agents can store materials in their own spot, transfer them to teammates, and point at or show items to others. Messages can be broadcast or addressed to named teammates, while shared whiteboard notes persist until edited.

\begin{figure}[t]
\centering
\includegraphics[width=\textwidth]{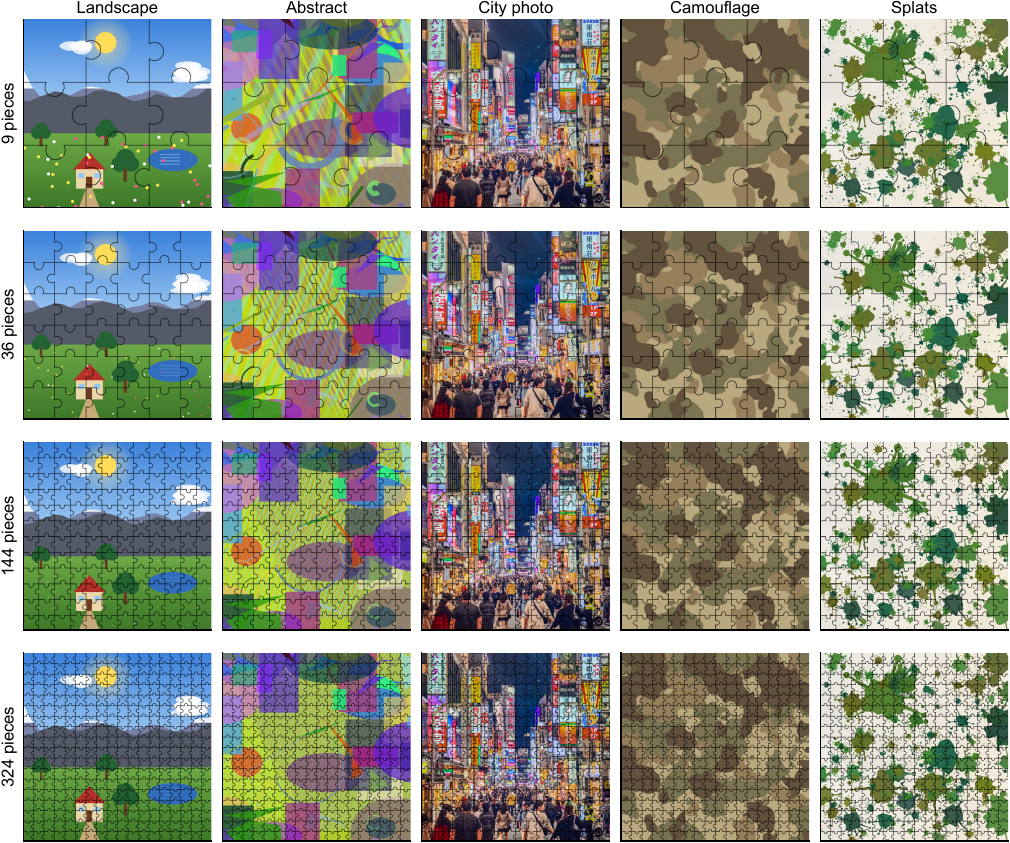}
\caption{\textbf{The five puzzle pictures at each size.} Each puzzle is shown assembled, with the cut of every piece drawn in. All models and team sizes start from the same shuffled layout of each puzzle.}
\label{fig:apppuzzles}
\end{figure}

\begin{figure}[t]
\centering
\includegraphics[width=\textwidth]{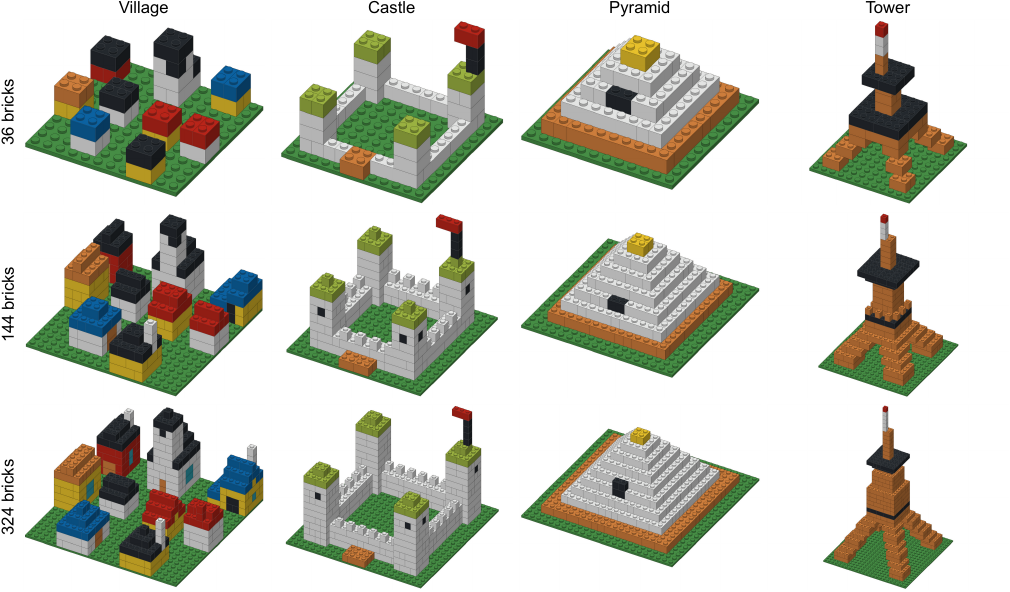}
\caption{\textbf{The four 3D structure designs at each size,} seen from the front. Builds with 36, 144, and 324 bricks use baseplates of 12, 18, and 24 studs, so each design is drawn at a larger scale as the brick count grows.}
\label{fig:appstructures}
\end{figure}

\begin{figure}[t]
\centering
\includegraphics[width=0.92\textwidth]{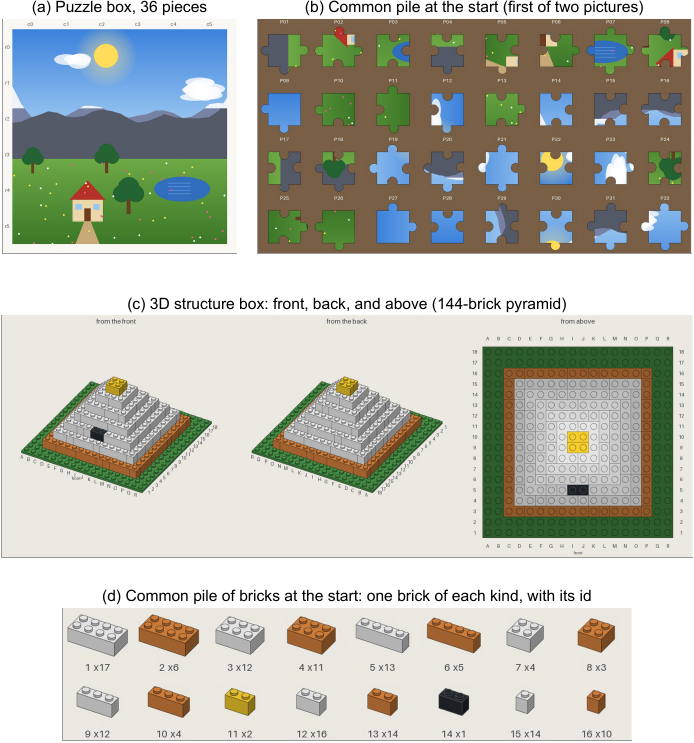}
\caption{\textbf{What agents see at the start of a run.} Images from one agent's first message on the 36-piece landscape puzzle (a, b) and on the 144-brick pyramid with about 25\% heavy bricks (c, d). A large pile of loose pieces is split over several pictures.}
\label{fig:appviews}
\end{figure}

\paragraph{Images and assembly rules.} Jigsaws use five images: a drawn landscape, an abstract pattern, a city photograph, a camouflage pattern, and colored splats. The 3D structure designs are pyramid, tower, castle, and village. Builds with 36, 144, and 324 bricks use baseplates of 12, 18, and 24 studs, respectively. Bricks of the same size and color are interchangeable, and placements must be supported. Agents can assemble sections on individual plates before attaching them to the shared model. Each agent has a name used for directed messages and help calls. \Cref{fig:apppuzzles} shows every picture at each puzzle size and \cref{fig:appstructures} every design at each 3D structure size. \Cref{fig:appviews} shows the box and the common pile as agents first see them.

\paragraph{Joint-lift protocol.} Agents are told that some bricks require help but discover their lifting requirements by attempting to move them. Calling \texttt{help} puts an agent on standby for a named teammate for up to five minutes. The helper contributes to that teammate's lifts until the timeout expires, the run ends, or the helper handles a brick itself.

\paragraph{Weight assignment.} For each design and size, we rank brick types by stud count and then length, marking the largest types as heavy until about 25\% or 50\% of bricks require help. The heaviest types require three agents; other heavy types require two. Weight is determined by size, regardless of color. As all bricks of a type receive the same weight, the actual heavy-brick proportion varies by design (\cref{tab:heavyshare}), averaging 24\% and 50\% at the two levels. An assembled section weighs as much as its constituent bricks combined and requires at most four agents to lift.

\begin{table}[htb]
\centering
\small
\begin{tabular}{@{}lcccccc@{}}
\toprule
 & \multicolumn{3}{c}{About 25\% heavy} & \multicolumn{3}{c}{About 50\% heavy} \\
\cmidrule(lr){2-4}\cmidrule(l){5-7}
Design & 36 & 144 & 324 & 36 & 144 & 324 \\
\midrule
Pyramid & 25 & 32 & 27 & 53 & 49 & 47 \\
Tower & 28 & 25 & 23 & 67 & 49 & 46 \\
Castle & 19 & 24 & 22 & 47 & 40 & 44 \\
Village & 22 & 26 & 21 & 28 & 48 & 64 \\
\bottomrule
\end{tabular}
\caption{\textbf{Share of heavy bricks (\%)} in each weighted setting, by design and number of bricks.}
\label{tab:heavyshare}
\end{table}

\paragraph{Scoring.} A jigsaw piece is correct when its cell and rotation match the target. For 3D structures, we compare the model with the target stud by stud at each layer, counting a stud as correct when it is covered by a brick of the target color. A run is solved when every piece or stud is correct. Scores are recorded after each action to produce the progress curves in \cref{fig:appjigsaw,fig:app3d}.

\section{Agent Prompts}
\label{app:prompts}

Each agent receives a system prompt that describes the task, the table, and the time each action takes, followed by a first message with the box picture and the common pile. The prompt describes what agents can do but not how to divide the work. In a given setting, all four models receive the same text apart from the agents' names. The prompts below are copied from runs: agent Ada on the 36-piece landscape puzzle, alone and in a team of four, and agent Ada in a team of four on the 144-brick pyramid. The number of pieces or bricks, the grid or baseplate size, and the teammates' names follow the setting. Tool definitions accompany the prompt (\cref{tab:tools}). After each turn, agents receive their tool results, what teammates said and did in the meantime, and what each teammate is doing. Bracketed italic text marks where a picture is attached.

\FloatBarrier  
\subsection{Puzzles}
\label{app:prompts:jigsaw}

\noindent\begin{minipage}{\textwidth}  
\subsubsection*{System prompt, team of four}
\begin{prompt}
You are Ada. You and Ben, Cleo and Dev are doing a jigsaw puzzle together at a table: 6 x 6 = 36 pieces.

How it works
- There are no turns. Everyone acts at once and the world keeps going while you think: the longer you deliberate, the more time passes before you act, and the others may say or do things meanwhile. You find out what happened the next time you act.
- Each time you act, call one or more tools; they happen in order, one after another. Then you get their results, plus what the others said and did in the meantime and what each of them is doing right now.
- Everything said out loud is heard by everyone at the table. You can address particular people with `to`; the others still hear it.
- There is a shared whiteboard that anyone can write notes on, rewrite or erase. You'll notice when someone writes on it; reading it is up to you.
- If there's nothing useful for you to do right now, call `wait`. You'll be back as soon as something is said, shown or pointed out to you (or to everyone) or you're handed something.
- Every response needs at least one tool call.

The table
- The pieces start in a common pile: shuffled, turned every which way. Everything on the table is in plain view.
- You have your own spot in front of you. Pull pieces there to work on them (`take`); nobody else can take pieces from your spot. You can hand pieces to someone (`give`), or move them to the common pile or to another pile on the table, which anyone can start (`put`). If you want pieces that are in someone else's spot, ask them.
- You can handle any piece that is in a shared pile or in your own spot: turn it, point at it, hold it up for everyone to see, or put it into the puzzle.
- You can try fitting two pieces from your spot together, one side against another: they either lock that way or they don't. If they lock, they stay joined, so you can build a section in front of you and put the whole thing into the puzzle in one go.

The puzzle
- The picture on the box is in your first message (and you can look at the box again any time). The puzzle is assembled on a 6 x 6 grid: r0 is the top row of the picture, c0 the leftmost column.
- Every piece has its own unique cut. Each side has a tab sticking out, a slot cut in, or a flat edge; flat edges only occur along the outer border of the picture. A piece only locks into its true neighbours, the right way round.
- To place a piece, give the cell and how many clockwise quarter turns to give it first, relative to how it lies now. It won't go in if it doesn't lock with the pieces already next to it, or if a side facing the outer border isn't flat. With no neighbours in place yet, a piece can go in somewhere wrong, so check against the picture. Anyone can take a piece back out, or slide pieces that are in the puzzle (with any pieces connected to them) somewhere else in it.
- The puzzle is done when every piece is in its right place.

Time costs: looking over the table 1 s + 0.06 s per piece in view, at the puzzle 1.5 s, at the box 1 s, inspecting a piece 1 s, turning a piece 0.5 s, taking 1 s + 0.3 s per piece, putting 1 s + 0.3 s per piece, giving 1.5 s + 0.3 s per piece, trying a fit 1.5 s, pulling a piece off a group 1 s, pointing 0.5 s, holding pieces up 1.5 s, placing 2 s, moving pieces within the puzzle 2 s + 0.3 s per piece, removing 1.5 s, reading the whiteboard 1.5 s. Speaking takes as long as saying it out loud (about 2.5 words per second). Writing on the whiteboard takes 1 s + 1 s per word.

How you organize yourselves is up to you.
\end{prompt}
\end{minipage}
\par\bigskip

\noindent\begin{minipage}{\textwidth}  
\subsubsection*{System prompt, single agent}
A single agent receives a shorter prompt without the lines about teammates, speaking, the whiteboard, waiting, handing pieces over, pointing, and holding pieces up.
\begin{prompt}
You are Ada. You are doing a jigsaw puzzle at a table: 6 x 6 = 36 pieces.

How it works
- Time passes while you think: the longer you deliberate, the more time passes before you act.
- Each time you act, call one or more tools; they happen in order, one after another. Then you get their results.
- Every response needs at least one tool call.

The table
- The pieces start in a common pile: shuffled, turned every which way. Everything on the table is in plain view.
- You have a spot in front of you to work on pieces (`take`), and you can move pieces into other piles on the table (`put`).
- You can handle any piece that is in a shared pile or in a spot: turn it, or put it into the puzzle.
- You can try fitting two pieces from your spot together, one side against another: they either lock that way or they don't. If they lock, they stay joined, so you can build a section in front of you and put the whole thing into the puzzle in one go.

The puzzle
- The picture on the box is in your first message (and you can look at the box again any time). The puzzle is assembled on a 6 x 6 grid: r0 is the top row of the picture, c0 the leftmost column.
- Every piece has its own unique cut. Each side has a tab sticking out, a slot cut in, or a flat edge; flat edges only occur along the outer border of the picture. A piece only locks into its true neighbours, the right way round.
- To place a piece, give the cell and how many clockwise quarter turns to give it first, relative to how it lies now. It won't go in if it doesn't lock with the pieces already next to it, or if a side facing the outer border isn't flat. With no neighbours in place yet, a piece can go in somewhere wrong, so check against the picture. Anyone can take a piece back out, or slide pieces that are in the puzzle (with any pieces connected to them) somewhere else in it.
- The puzzle is done when every piece is in its right place.

Time costs: looking over the table 1 s + 0.06 s per piece in view, at the puzzle 1.5 s, at the box 1 s, inspecting a piece 1 s, turning a piece 0.5 s, taking 1 s + 0.3 s per piece, putting 1 s + 0.3 s per piece, trying a fit 1.5 s, pulling a piece off a group 1 s, placing 2 s, moving pieces within the puzzle 2 s + 0.3 s per piece, removing 1.5 s.
\end{prompt}
\end{minipage}
\par\bigskip

\noindent\begin{minipage}{\textwidth}  
\subsubsection*{First message, team of four}
\begin{prompt}
The picture on the box:
(*\textit{[picture: \cref{fig:appviews}a]}*)
[t = 0.0s]
The pieces have just been tipped out of the box into a pile on the table: shuffled, turned every which way. Ben, Cleo and Dev are at the table with you.
The common pile (36 pieces), part 1 of 2:
(*\textit{[picture: \cref{fig:appviews}b]}*)
The common pile (36 pieces), part 2 of 2:
(*\textit{[picture]}*)
Puzzle: 0/36 pieces in. Common pile: 36 pieces. Your spot: empty. Whiteboard: 0 note(s).
\end{prompt}
\end{minipage}
\par\bigskip

\subsection{3D Structures}
\label{app:prompts:3d}

\noindent\begin{minipage}{\textwidth}  
\subsubsection*{System prompt, plain 3D structures}
\begin{prompt}
You are Ada. You and Ben, Cleo and Dev are building a brick model together at a table: 144 bricks on an 18 x 18 baseplate.

How it works
- There are no turns. Everyone acts at once and the world keeps going while you think: the longer you deliberate, the more time passes before you act, and the others may say or do things meanwhile. You find out what happened the next time you act.
- Each time you act, call one or more tools; they happen in order, one after another. Then you get their results, plus what the others said and did in the meantime and what each of them is doing right now.
- Everything said out loud is heard by everyone at the table. You can address particular people with `to`; the others still hear it.
- There is a shared whiteboard that anyone can write notes on, rewrite or erase. You'll notice when someone writes on it; reading it is up to you.
- If there's nothing useful for you to do right now, call `wait`. You'll be back as soon as something is said, shown or pointed out to you (or to everyone) or you're handed something.
- Every response needs at least one tool call.

The table
- The bricks start in a common pile. Everything on the table is in plain view. The box held exactly the bricks the model takes, no spares.
- Bricks of one kind (the same size and colour) are all alike, so a kind goes by one id, the number under its picture in a pile, and a pile shows how many of each kind it holds: 3 ×10 is ten of brick 3. To take, put or give bricks, say which kinds and how many of each.
- You have your own spot in front of you. Pull bricks there to have them to hand (`take`); nobody else can take bricks from your spot. You can hand bricks to someone (`give`), or move them to the common pile or to another pile on the table, which anyone can start (`put`). If you want bricks that are in someone else's spot, ask them.
- You can use any brick that is in a shared pile or in your own spot: put it on the model or on your plate, point at it or hold it up for everyone to see.

The model
- The box is in your first message (and you can look at it again any time): the finished model from the front, from the back and from above. It's built on an 18 x 18 baseplate whose studs are named like a chessboard: letters A to R from left to right as seen from the front, and numbers 1 to 18 from the front edge to the back. Layer 1 is on the baseplate, layer 2 on top of that, and so on.
- To put a brick on, say the stud under its corner nearest A1 and which way it runs: turn 0, long side left to right (along the letters), or turn 1, long side front to back (along the numbers). It's pressed straight down and stops on the highest brick under any part of it, held by its studs even where it hangs out over a gap.
- Nothing can be pushed in under a brick afterwards, so order matters: whatever goes under something that hangs out over it has to go in first.
- Any brick snaps onto any studs, so nothing tells you whether a brick is where it should be: check against the box. Anyone can take a brick off the model, into their own spot, as long as nothing sits on it.
- You also have a plate of your own in front of you, the size of the baseplate and with its studs named the same way, for building a section by itself: `place` and `remove` work on it the same way (on "plate"). Bricks joined to each other by their studs make a section, and a section moves whole: `attach` presses a section from your plate onto the model in one go (over the same studs, or shifted and turned), and it drops as one onto whatever is highest under any part of it; `lift` takes a whole section off the model onto your plate. Bricks that only stand side by side, with nothing joining them, are separate sections. Anyone can look at anyone's plate (`look_at_model`), as at the model.
- The model is done when it matches the box exactly: every place the box has a brick filled with the right colour, and nothing anywhere else. Bricks of one kind are interchangeable, and any bricks that fill the same places with the same colours will do.

Time costs: looking over the table 1 s + 0.1 s per kind in view, at the model 1.5 s, at the box 1 s, taking 1 s + 0.3 s per brick, putting 1 s + 0.3 s per brick, giving 1.5 s + 0.3 s per brick, pointing 0.5 s, holding bricks up 1.5 s, putting a brick on 2 s, taking one off 1.5 s, pressing a section on 2 s, lifting one off 1.5 s, reading the whiteboard 1.5 s. Speaking takes as long as saying it out loud (about 2.5 words per second). Writing on the whiteboard takes 1 s + 1 s per word.

How you organize yourselves is up to you.
\end{prompt}
\end{minipage}
\par\bigskip

\noindent\begin{minipage}{\textwidth}  
\subsubsection*{Addition for weighted 3D structures}
Weighted 3D structures receive the same prompt with the following section inserted before the time costs, which also list ``going over to lend a hand 1 s''.
\begin{prompt}
Weight
- The bricks aren't all the same weight, and some are too heavy for one person to lift. Nothing on a brick says what it weighs. You find out by trying: a lift that's too heavy won't budge, and you're told so, though not how many people it would take. Trying takes as long as the lift itself.
- Sliding bricks around the table (`take`, `put`, `give`) is no trouble; it's lifting one on or off the model or a plate that takes the hands. A section weighs what its bricks weigh together.
- To lend someone a hand, `help` them: for as long as you say, up to 300 s, you stand by them, and whatever they lift in that time you lift with them. You can talk and look around meanwhile; doing anything else with your hands means letting go.
\end{prompt}
\end{minipage}
\par\bigskip

\noindent\begin{minipage}{\textwidth}  
\subsubsection*{First message, weighted 3D structure}
\begin{prompt}
The picture on the box:
(*\textit{[picture: \cref{fig:appviews}c]}*)
[t = 0.0s]
The bricks have just been tipped out of the box into a pile on the table. Bricks of one kind (the same size and colour) are all alike, so a kind goes by one id, and a pile shows how many of each kind it holds. Ben, Cleo and Dev are at the table with you.
The common pile (144 bricks, 16 kinds): 1 ×17, 2 ×6, 3 ×12, 4 ×11, 5 ×13, 6 ×5, 7 ×4, 8 ×3, 9 ×12, 10 ×4, 11 ×2, 12 ×16, 13 ×14, 14 ×1, 15 ×14, 16 ×10
(*\textit{[picture: \cref{fig:appviews}d]}*)
Model: 0/144 bricks on. Common pile: 144 bricks. Your spot: empty. Whiteboard: 0 note(s).
\end{prompt}
\end{minipage}
\par\bigskip

\section{Experiment Details}
\label{app:exp}

\paragraph{Models and teams.} We evaluate \gpt, \claude, \argon, and \kimi on all tasks, all at medium reasoning effort. Jigsaw teams range from 1 to 32 agents and 3D structure teams from 4 to 16. Each setting uses all five images or four designs; 3D structures are evaluated without weights and at two levels of heavy bricks. This gives 550 puzzle runs and 432 3D structure runs. \Cref{tab:grid} lists the settings.

\paragraph{Limits and measures.} We report solve rate, final correctness, and time to reach 50\% or 90\% correctness. Runs end at full correctness, a task-size-dependent time limit, or a cost cap (\cref{tab:grid}).

\paragraph{Measuring speed.} For each setting, let $T(n)$ be the time at which the mean progress curve for $n$ agents first reaches 50\% correctness. We report the speedup over one agent, $S(n)=T(1)/T(n)$, and the speedup from doubling the team, $D(n)=T(n)/T(2n)$. Linear scaling gives $S(n)=n$ and $D(n)=2$.

\paragraph{Experimental grid.} \Cref{tab:grid} lists settings and stopping limits. All combinations were run except \claude with 12 agents on the 144- and 324-piece puzzles. Agents use medium reasoning effort in separate conversations, dropping the oldest images as context limits approach. Each jigsaw entry in the main results table averages 15 runs and each plain 3D structure entry averages 12: five images or four designs with teams of 4, 8, and 16 agents. Weighted entries average 24 runs across both weight levels. Cross-task summaries use \gpt, \claude, and \argon at 36, 144, and 324 pieces or bricks with teams of 4, 8, and 16 agents.

\begin{table}[t]
\centering
\footnotesize
\setlength{\tabcolsep}{1.9pt}
\begin{tabular}{@{}llll@{}}
\toprule
 & Puzzles & Plain 3D structures & Weighted 3D structures \\
\midrule
Models & \makecell[l]{GPT, Claude,\\Argon, Kimi} & \makecell[l]{GPT, Claude,\\Argon, Kimi} & \makecell[l]{GPT, Claude,\\Argon, Kimi} \\
Team sizes & 1, 2, 4, 8, 12, 16, 32 & 4, 8, 16 & 4, 8, 16 \\
Sizes & 9, 36, 144, 324 & 36, 144, 324 & 36, 144, 324 \\
Layouts & 5 pictures & 4 designs & 4 designs $\times$ 2 levels \\
Time limit (min) & 10, 30, 60, 90 & 30, 60, 90 & 30, 60, 90 \\
Cost cap per run & \$5, \$25, \$60, \$150 & \$50 & \$50 \\
Runs & 550 & 144 & 288 \\
\bottomrule
\end{tabular}
\caption{\textbf{Grid and limits.} Sizes are pieces for puzzles and bricks for 3D structures; time limits and cost caps follow the sizes in order.}
\label{tab:grid}
\end{table}

\paragraph{Jigsaw speedup summaries.} Median speedups per doubling use \gpt, \claude, and \argon on 36-, 144-, and 324-piece puzzles. A model--size combination contributes only when the mean progress curves for both team sizes reach 50\% correctness.

\begin{table}[t]
\centering
\small
\begin{tabular}{@{}lccccccccc@{}}
\toprule
 & \multicolumn{3}{c}{Puzzles (pieces)} & \multicolumn{3}{c}{Plain 3D structures (bricks)} & \multicolumn{3}{c}{Weighted 3D structures (bricks)} \\
\cmidrule(lr){2-4}\cmidrule(lr){5-7}\cmidrule(l){8-10}
Model & 36 & 144 & 324 & 36 & 144 & 324 & 36 & 144 & 324 \\
\midrule
\gpt & 100 / 100 & 100 / 100 & 60 / 89 & 100 / 100 & 50 / 92 & 25 / 80 & 92 / 99 & 58 / 92 & 25 / 79 \\
\claude & 100 / 100 & 60 / 86 & 27 / 59 & 33 / 72 & 25 / 74 & 25 / 76 & 42 / 72 & 25 / 74 & 25 / 71 \\
\argon & 100 / 100 & 60 / 81 & 20 / 58 & 83 / 88 & 33 / 80 & 17 / 74 & 92 / 97 & 25 / 77 & 21 / 78 \\
\kimi & 13 / 50 & 0 / 13 & 0 / 3 & 0 / 34 & 17 / 47 & 8 / 50 & 0 / 32 & 12 / 44 & 0 / 42 \\
\bottomrule
\end{tabular}
\caption{\textbf{Overall results.} Solve rate / mean final correctness (\%), averaged over teams of 4, 8, and 16 agents. Cross-task summaries use \gpt, \claude, and \argon.}
\label{tab:overall}
\end{table}

\section{Scaling-Law Fits}
\label{app:scaling}

We fit three models to $T(n)$, the time at which the mean progress curve for $n$ agents first reaches 50\% correctness. Each model has a free scale $a$, so the fits use only the team sizes that reach 50\%, and we minimize the squared error in $\log T$.
\begin{itemize}
\item Amdahl's law: $T(n)=a\left((1-p)+p/n\right)$, with serial share $s=1-p$ and maximum speedup $1/s$.
\item Universal Scalability Law: $T(n)=a\left(1+\alpha(n-1)+\beta n(n-1)\right)/n$, with contention $\alpha$ and coordination cost $\beta$. When $\beta>0$, teams are fastest at $n^*=\sqrt{(1-\alpha)/\beta}$ agents.
\item Power law: $T(n)=a\,n^{-b}$.
\end{itemize}
Pooled rows average the curves of \gpt, \claude, and \argon and use team sizes that all three models ran. Errors are root-mean-square errors in $\log T$, so 7 means a typical miss of about 7\%.

\begin{table}[t]
\centering
\small
\begin{tabular}{@{}llcccccccc@{}}
\toprule
 & & \multicolumn{3}{c}{Amdahl} & \multicolumn{4}{c}{Universal Scalability Law} & Power \\
\cmidrule(lr){3-5}\cmidrule(lr){6-9}\cmidrule(l){10-10}
Models, pieces & Teams & $s$ (\%) & Max speedup & Error (\%) & $\alpha$ & $\beta$ & $n^*$ & Error (\%) & $b$ \\
\midrule
All models, 36 & 1--32 & 21 & 5 & 7 & 0.211 & 0.0000 & -- & 7 & 0.42 \\
All models, 144 & 1--32 & 7 & 14 & 7 & 0.070 & 0.0000 & -- & 7 & 0.68 \\
All models, 324 & 4--32 & 9 & 11 & 7 & 0.023 & 0.0016 & 25 & 2 & 0.48 \\
\midrule
\gpt, 144 & 1--32 & 6 & 17 & 7 & 0.060 & 0.0000 & -- & 7 & 0.71 \\
\claude, 144 & 1--32 & 16 & 6 & 6 & 0.155 & 0.0000 & -- & 6 & 0.49 \\
\argon, 144 & 1--32 & 7 & 15 & 9 & 0.056 & 0.0004 & 47 & 9 & 0.68 \\
\gpt, 324 & 2--32 & 4 & 28 & 6 & 0.019 & 0.0005 & 43 & 4 & 0.76 \\
\claude, 324 & 4--32 & 7 & 15 & 6 & 0.068 & 0.0000 & -- & 6 & 0.55 \\
\argon, 324 & 8--32 & 13 & 8 & 4 & 0.132 & 0.0000 & -- & 4 & 0.30 \\
\bottomrule
\end{tabular}
\caption{\textbf{Scaling-law fits for puzzles.} Time to reach 50\% correctness by team size. $s$: Amdahl serial share. $n^*$: team size at which the Universal Scalability Law predicts the fastest teams (--: no coordination cost, so teams never slow down). $b$: power-law exponent; linear scaling gives $b=1$.}
\label{tab:scalingjig}
\end{table}

\begin{table}[t]
\centering
\small
\setlength{\tabcolsep}{3.5pt}
\begin{tabular}{@{}lcccccccc@{}}
\toprule
 & & \multicolumn{3}{c}{$T(n)$ (min)} & & & \\
\cmidrule(lr){3-5}
Task & Bricks & 4 & 8 & 16 & $s$ (\%) & Max & $b$ \\
\midrule
Plain & 36 & 2.3 & 2.2 & 2.2 & 75 & 1.3 & 0.04 \\
Plain & 144 & 4.8 & 4.2 & 3.8 & 41 & 2.5 & 0.16 \\
Plain & 324 & 7.9 & 7.3 & 5.5 & 28 & 3.6 & 0.26 \\
Weighted & 36 & 2.9 & 2.4 & 1.8 & 21 & 4.9 & 0.34 \\
Weighted & 144 & 9.1 & 5.9 & 4.1 & 8 & 12.5 & 0.59 \\
Weighted & 324 & 13.8 & 10.4 & 7.4 & 13 & 7.4 & 0.45 \\
\bottomrule
\end{tabular}
\caption{\textbf{Amdahl fits for 3D structures.} Pooled curves of \gpt, \claude, and \argon over all designs. With three team sizes, the maximum speedup is an extrapolation beyond 16 agents.}
\label{tab:scaling3d}
\end{table}

\section{Progress Curves for Every Setting}
\label{app:curves}

\begin{figure}[t]
\centering
\includegraphics[width=0.5\textwidth]{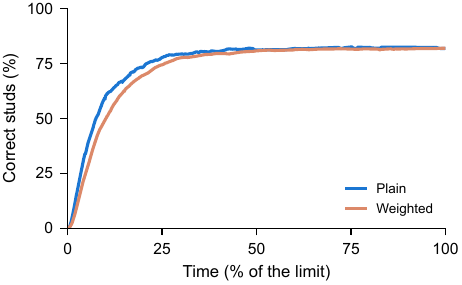}
\caption{\textbf{3D structure progress over time.} Mean share of correct studs over the time limit for plain and weighted 3D structures (\gpt, \claude, and \argon; all sizes and teams). Weighted teams start slower and catch up by half of the time limit.}
\label{fig:progress3d}
\end{figure}

\begin{figure}[t]
\centering
\includegraphics[width=\textwidth]{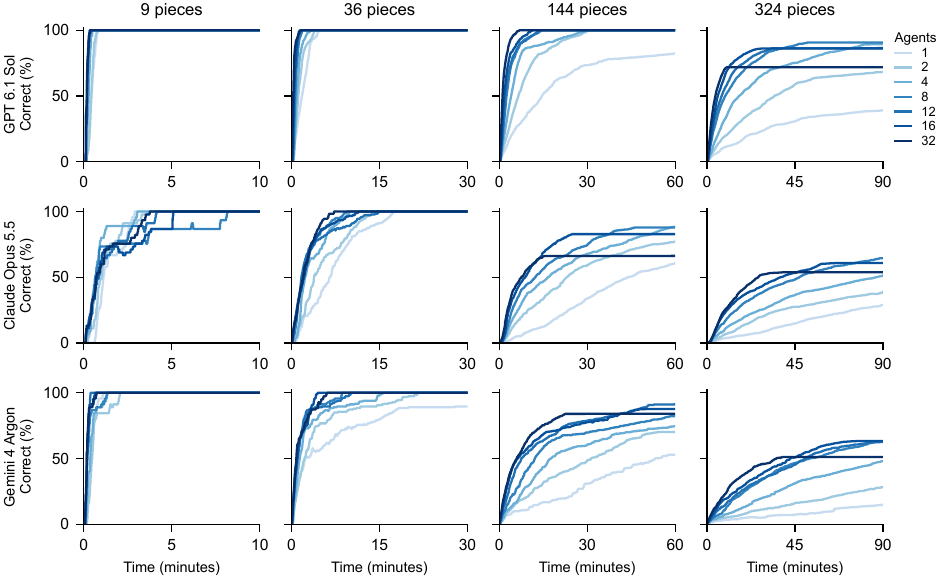}
\caption{\textbf{Progress on the jigsaw for every model, size, and team size.} Mean share of correct pieces over the time limit. Darker lines show larger teams.}
\label{fig:appjigsaw}
\end{figure}

\begin{figure}[t]
\centering
\includegraphics[width=\textwidth]{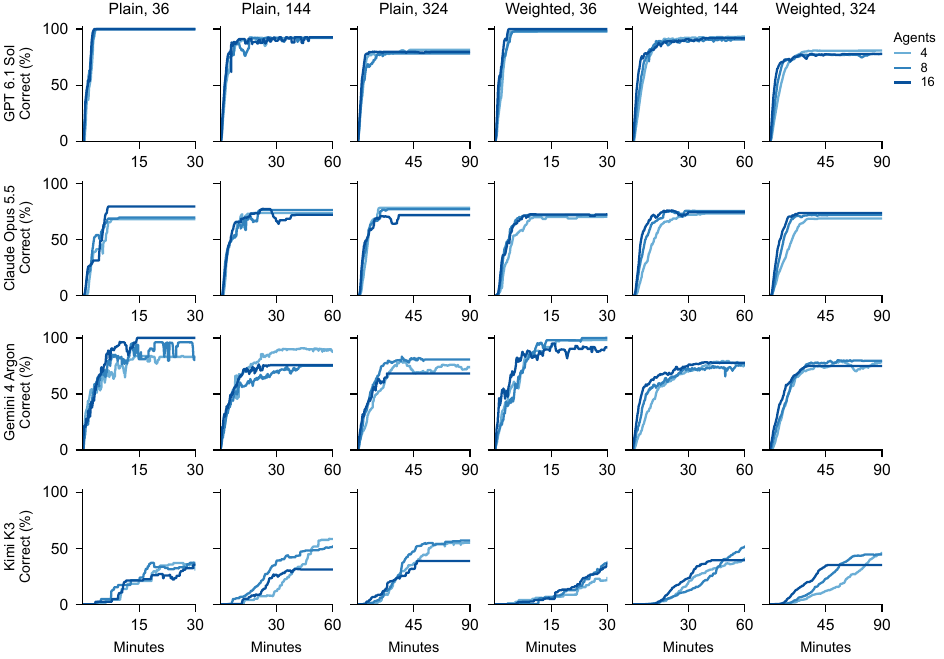}
\caption{\textbf{Progress on 3D structures for every model, size, and team size.} Mean share of correct studs over the time limit, on plain 3D structures (left) and weighted 3D structures (right). Darker lines show larger teams.}
\label{fig:app3d}
\end{figure}

\Cref{fig:appjigsaw,fig:app3d} show the mean progress curves for every model, size, and team size. Each curve averages the runs of one setting: five pictures for the jigsaw, four designs for plain 3D structures, and eight runs for weighted 3D structures. A curve holds its last value once a run ends.

\section{Behavior Measures and Judges}
\label{app:behavior}

\paragraph{Log measures.} We compute the measures in \cref{tab:measures} from each run's event log. Per-minute rates are normalized by team size and run duration. Cross-task comparisons use the models, task sizes, and team sizes specified in \cref{app:exp}. We first average within each combination, then across combinations.

\begin{table}[t]
\centering
\small
\setlength{\tabcolsep}{4pt}
\begin{tabular}{@{}p{0.33\columnwidth}p{0.62\columnwidth}@{}}
\toprule
Measure & Definition \\
\midrule
Messages per minute & Messages sent per agent per minute. \\
Words per message & Mean number of words in a message. \\
Directed messages & Share of messages addressed to named teammates. \\
Collisions & Actions that fail because another agent took the piece first, per agent per minute. \\
View age & Time since the agent last looked at the build, when it places a piece. \\
Whiteboard notes & Notes written or edited per run. \\
Questions answered & Share of directed questions answered by their recipient. \\
Correct work removed & Removals of correctly placed pieces or bricks per 100 placements. \\
Never placed & Share of agents that never place or attach a piece. \\
Time helping & Share of agent time spent on standby to help a teammate lift. \\
Repeat solo lift & A failed solo lift of a type the same agent previously failed to lift alone, after observing that earlier failure. \\
\bottomrule
\end{tabular}
\caption{\textbf{Log measures} used in Section 4 of the main paper.}
\label{tab:measures}
\end{table}

\paragraph{Behavioral judgments.} We sample up to two runs per task for each combination of \gpt, \claude, or \argon with a task size and team size. For \kimi, we sample up to two plain and two weighted runs per combination, giving 178 runs in total. Each judge receives all messages and whiteboard notes, failed heavy lifts and help calls, and minute-by-minute summaries of actions, failures, removals, and progress. \gpt and \claude independently complete the same rubric at medium reasoning effort. We report labels only when both judges agree and check quoted evidence against the logs; 98\% to 99\% of quotations match word for word. \Cref{tab:judges} reports agreement for the labels used in the main paper.

\begin{table}[t]
\centering
\small
\begin{tabular}{@{}lc@{}}
\toprule
Label & Judges agree \\
\midrule
Claims that the build is finished when it is not & 89\% \\
Gives up with time left & 94\% \\
Talks past each other (frequent) & 76\% \\
\bottomrule
\end{tabular}
\caption{\textbf{Judge labels} used in the main paper, with the share of the 178 runs on which the two judges give the same label.}
\label{tab:judges}
\end{table}

\section{Visual Complexity Measures}
\label{app:visual}

\begin{table}[t]
\centering
\small
\setlength{\tabcolsep}{2.2pt}
\begin{tabular}{@{}lccccc@{}}
\toprule
Design & Layers & Studs/layer & Parts & Correct (\%) & Speedup \\
\midrule
Pyramid & 9 & 135 & 1 & 100 & 1.27$\times$ \\
Tower & 37 & 37 & 1 & 64 & 0.67$\times$ \\
Castle & 16 & 62 & 1 & 84 & 1.49$\times$ \\
Village & 11 & 72 & 9 & 80 & 1.56$\times$ \\
\midrule
Picture & \multicolumn{2}{c}{Color autocorrelation} & Solved & Correct (\%) & \\
\midrule
Landscape & \multicolumn{2}{c}{0.83} & 30/40 & 90 & \\
Abstract & \multicolumn{2}{c}{0.74} & 29/40 & 91 & \\
City photo & \multicolumn{2}{c}{0.61} & 19/40 & 77 & \\
Camouflage & \multicolumn{2}{c}{0.52} & 7/40 & 50 & \\
Splats & \multicolumn{2}{c}{0.43} & 6/40 & 49 & \\
\bottomrule
\end{tabular}
\caption{\textbf{Geometry, visual ambiguity, and task performance.} Top: shape of each 3D structure design at 324 bricks, the mean share of correct studs at the end over all sizes, and the speedup on plain 3D structures from 4 to 16 agents. Bottom: spatial color autocorrelation (Moran's I) of each jigsaw picture, and results at 144 and 324 pieces.}
\label{tab:hard}
\end{table}

\paragraph{Visual complexity.} We measure spatial color autocorrelation with Moran's $I$ of piece mean colors in Lab space. Let $\mathbf{z}_i$ be piece $i$'s mean color minus the mean across all $N$ pieces. Then
\[
I=\frac{N}{W}\frac{\sum_{i,j}w_{ij}\mathbf{z}_i^\top\mathbf{z}_j}{\sum_i\lVert\mathbf{z}_i\rVert^2},
\]
where $w_{ij}=1$ for horizontally or vertically adjacent pieces and zero otherwise, and $W=\sum_{i,j}w_{ij}$. Higher values indicate greater color similarity between neighboring pieces. We compute $I$ at 144 and 324 pieces and average the two values for each picture. Studs per layer is the total stud count divided by the number of layers. Parts counts groups of bricks that are separate on the baseplate.

\paragraph{Perimeter per layer.} We measure the distance around each layer in studs, counting edges between filled and empty stud positions. We average over layers and then over task sizes. Perimetermeasures the distance around a layer; studs per layer measures the amount of material in it.

\clearpage

\end{document}